\pdfoutput=1
\documentclass[conference,a4paper]{IEEEtran}
\IEEEoverridecommandlockouts
\usepackage{booktabs}
\usepackage{multirow}
\usepackage{amsmath}
\usepackage{amssymb}
\usepackage{graphicx}
\usepackage{xcolor}
\usepackage{url}
\usepackage{balance}
\usepackage{tikz}
\usetikzlibrary{arrows.meta,positioning}
\title{Simple Baselines for Action Recognition Under Visual Detail Loss: Training, Capacity, and Fusion}

\author{\IEEEauthorblockN{Md Ashik Khan\textsuperscript{1},
Sawrav Das\textsuperscript{2},
Jungpil Shin\textsuperscript{3},
Abu Saleh Musa Miah\textsuperscript{4}}
\IEEEauthorblockA{\textsuperscript{1}Department of Computer Science and Engineering, Indian Institute of Technology Kharagpur, Kharagpur 721302, India}
\IEEEauthorblockA{\textsuperscript{2}Department of Electrical and Electronic Engineering, Dhaka International University, Dhaka-1212, Bangladesh}
\IEEEauthorblockA{\textsuperscript{3}School of Computer Science and Engineering, The University of Aizu, Aizuwakamatsu, Fukushima 965-0006, Japan}
\IEEEauthorblockA{\textsuperscript{4}Department of Computer Science and Engineering, University of Rajshahi, Rajshahi 6205, Bangladesh}
\IEEEauthorblockA{aasshhik98@gmail.com, sawravdas01@gmail.com, jpshin@u-aizu.ac.jp, musa.cse@ru.ac.bd}
}

\makeatletter
\def\ps@IEEEtitlepagestyle{%
  \def\@oddhead{}\def\@evenhead{}%
  \def\@oddfoot{\footnotesize\copyright~2026 IEEE. Accepted at the 29th International Conference on Computer and Information Technology (ICCIT 2026).\hfil}%
  \def\@evenfoot{}}
\makeatother

\begin{document}
\maketitle
\thispagestyle{IEEEtitlepagestyle}
\pagestyle{empty}

\begin{abstract}
Action recognition models evaluated on clean video may fail when downsampling, blur, or compression removes visual detail. Architectures proposed to address this are usually also trained on different data, so their reported robustness cannot be credited to the architecture alone. This study holds the training distribution fixed and asks what remains. Frozen ResNet-50, CLIP, Temporal Shift Module (TSM), and VideoMAE features are first compared on UCF101, HMDB51, and Tiny-VIRAT-v2 across nine quality conditions. No representation wins everywhere: CLIP overtakes VideoMAE under severe pixelation despite scoring lower on clean video, so clean accuracy does not predict degraded accuracy. Seven classification heads are then evaluated under a common mixed-quality protocol, including parameter-matched baselines and targeted ablations of the quality token and consistency loss. The largest observed increase accompanies mixed-quality supervision: VideoMAE reaches 44.94\% on UCF101 Pixel32, compared with 8.04\% for the raw-trained adapter, and a parameter-matched head reaches 51.36\%. Concatenating CLIP and VideoMAE features in a two-layer multilayer perceptron (MLP) reaches 64.63\%, while Q-DRIFT, a parameter-matched quality-conditioned transformer, reaches 61.12\%. Removing its quality token or its consistency loss produces no consistent reduction. On Tiny-VIRAT-v2 the fusion advantage disappears altogether, with the same MLP reaching 44.74\% macro-F1 against 44.47\% for the parameter-matched VideoMAE head. Architectural gains under visual degradation should therefore be established against parameter-matched baselines trained under the same protocol.
\end{abstract}


\section{Introduction}
Action recognition systems often process video with limited visual detail. Camera distance and spatial downsampling reduce the visible size of people and objects. Motion blur and defocus remove boundaries, while video compression alters texture and temporal information. These changes can remove the cues needed to distinguish actions. Accuracy on clean benchmark videos may therefore overestimate performance in practical settings.

Previous low-resolution methods transfer information from high-resolution video~\cite{chen2016semicoupled,xu2018fullycoupled}, and robustness studies show that corruption sensitivity depends on architecture, pretraining, and augmentation~\cite{schiappa2023robustness}. TinyVIRAT further demonstrates the difficulty of recognizing actions in naturally low-resolution surveillance video~\cite{demir2020tinyvirat,tirupattur2021tinyaction}. However, prior work does not clearly separate three factors in a frozen-encoder setting: the choice of representation, exposure to degraded training examples, and the design of the fusion head. Without this separation, an improvement over a raw-trained baseline may be attributed incorrectly to a new architecture.

This study separates these factors in two steps. First, ResNet-50, CLIP, TSM, and VideoMAE features are evaluated under nine quality conditions. With raw-only training, VideoMAE performs best on clean, blurred, and compressed video, whereas CLIP performs best under the most severe pixelation. TSM performs well on clean UCF101 and HMDB51 but loses most of its accuracy under Pixel32 and Blur8. The relative performance of the representations therefore depends on the type of degradation.

Second, seven heads are trained under the same mixed-quality protocol. They include CLIP-only and VideoMAE-only heads, a parameter-matched VideoMAE head, a simple CLIP--VideoMAE concatenation MLP, and three variants of Q-DRIFT. Q-DRIFT uses transformer fusion, a feature-derived quality token, class queries, and consistency regularization. The controlled results show that mixed-quality training explains a large part of the improvement over raw-trained VideoMAE. Combining CLIP and VideoMAE provides an additional gain, but the simple MLP performs better than Q-DRIFT on UCF101 and HMDB51. The quality-token and consistency-loss ablations do not identify a consistent benefit from either component.

Our contributions are:
\begin{itemize}
    \item A three-seed evaluation of four frozen representations on three datasets and nine quality conditions, showing that representation rankings change with degradation.
    \item A controlled comparison that aligns the data, quality sampler, optimization, and seeds, with parameter-matched baselines and targeted objective ablations.
    \item Evidence that simple CLIP--VideoMAE fusion exceeds parameter-matched VideoMAE at Pixel32 by 13.27 percentage points on UCF101 and 10.90 points on HMDB51, and also exceeds Q-DRIFT under the same protocol.
    \item Additional evaluation of few-shot accuracy, model size, inference time, official Tiny-VIRAT-v2 validation, and a source-disjoint Tiny-VIRAT-v2 subset.
\end{itemize}

This evaluation uses frozen encoders and training degradations matched to the test conditions, isolating a controlled setting rather than chasing leaderboard numbers. Within that setting, mixed-quality supervision and complementary frozen features drive the robustness gain, not the quality-conditioned fusion design, so architecture claims should be checked against parameter-matched baselines. This distinction matters beyond the specific heads compared here, wherever a new fusion design is credited with a robustness gain.

\section{Related Work}
UCF101 contains 101 action classes from web videos~\cite{soomro2012ucf101}, and HMDB51 contains 51 human-motion classes~\cite{kuehne2011hmdb}. Inflated 3-D convolution provides a standard method for transferring image models to video~\cite{carreira2017i3d}. The Temporal Shift Module (TSM) adds temporal exchange to 2-D convolution with limited computation~\cite{lin2019tsm}. VideoMAE instead learns video features by reconstructing masked video tubes~\cite{tong2022videomae}. VideoMAE V2 extends this method with dual masking~\cite{wang2023videomaev2}. These methods improve action representations, but clean-video performance does not show how each responds to spatial detail loss.

Early methods for extremely low-resolution action recognition coupled high- and low-resolution spatial--temporal streams~\cite{chen2016semicoupled,xu2018fullycoupled}. Later work combined super-resolution with attention or knowledge distillation~\cite{purwanto2019extreme}. Action-oriented video super-resolution also optimized motion regions and temporal continuity instead of reconstruction quality alone~\cite{zhang2019actionsr}. These methods require a high-resolution teacher or an explicit reconstruction module. Blind video-quality models provide another approach by estimating perceptual quality from spatio-temporal features~\cite{li2019vsfa}. Q-DRIFT uses feature statistics to form a quality token, but uses the token for classification rather than quality prediction.

Schiappa et al. evaluated perturbed action datasets and found that robustness depends on architecture, pretraining, and augmentation~\cite{schiappa2023robustness}. A recent image-domain study separately attributes robust generalization to architecture, pre-training, and optimization strategy, and finds that training choices contribute as much as architectural ones~\cite{heuillet2025robustgeneralization}. This study extends that attribution question to video, isolating the fusion architecture from the training distribution. DirecFormer studies changes in temporal order~\cite{truong2022direcformer}, while adversarial augmentation generates difficult training views under realistic distribution shifts~\cite{kim2024adversarial}. TinyVIRAT provides naturally low-resolution, multi-label surveillance clips~\cite{demir2020tinyvirat}. Tiny-VIRAT-v2 and its challenge solution also show the importance of class imbalance and multi-resolution supervision~\cite{tirupattur2021tinyaction,chen2022tinywinner}. The present study differs by comparing several degradation families under a common frozen-feature protocol and by reporting a source-disjoint sensitivity analysis.

CLIP learns image features through image--text contrastive training~\cite{radford2021clip}, whereas VideoMAE learns spatial and temporal features through masked video reconstruction. AdaptFormer~\cite{chen2022adaptformer} and ST-Adapter~\cite{pan2022stadapter} insert small trainable modules into frozen transformers. In this study, both encoders remain unchanged and only an external classification head is trained. This design permits a direct comparison between single-representation heads, simple fusion, and quality-conditioned fusion. For Tiny-VIRAT-v2, asymmetric loss reduces the effect of easy negative labels~\cite{ridnik2021asl}. The experiments separately test whether consistency regularization improves the result.

\section{Method}
\subsection{Visual-quality conditions}
For each video we sample 16 frames uniformly. The raw condition uses the decoded frames directly. Pixel112, Pixel64, and Pixel32 first resize each frame to $112^2$, $64^2$, or $32^2$ pixels and then upsample to the encoder input size. Blur4 and Blur8 apply Gaussian blur with $\sigma=4$ and $\sigma=8$. JPEG25 uses quality 25. H264-35 and H264-45 use H.264 constant-rate factors 35 and 45. All models see the same temporal samples for a given video and condition.

\subsection{Fusion heads}
Let $c_t\in\mathbb{R}^{d_c}$ denote the normalized CLIP feature for frame $t\in\{1,\dots,16\}$, and let $v\in\mathbb{R}^{d_v}$ denote the normalized pooled VideoMAE feature. The simple-fusion head computes the mean CLIP feature $\bar c$, concatenates it with $v$, and applies a two-layer MLP:
\begin{equation}
 z=W_2\,\mathrm{Dropout}\!\left(\mathrm{GELU}\!\left(W_1\mathrm{LN}([\bar c,v])+b_1\right)\right)+b_2.
\end{equation}
The hidden width is 1,840, which gives 2.55M trainable parameters on UCF101. Q-DRIFT has 2.56M parameters, so the comparison controls approximately for head size.

Q-DRIFT (Quality-Conditioned Detail-Robust Image--Temporal Fusion Transformer) provides the structured fusion alternative. Learned projections first map the CLIP and VideoMAE features to a shared dimension $d=256$:
\begin{equation}
    x_t=W_c c_t, \qquad x_v=W_v v.
\end{equation}
Four statistics describe the input features: temporal variance of CLIP features, mean change between adjacent CLIP features, mean CLIP feature norm, and VideoMAE feature norm. An MLP maps these values to a quality token $x_q$. The model does not receive the degradation type or severity as input.

The token sequence $[x_v,x_q,x_1,\ldots,x_{16}]$ passes through a two-layer transformer with four attention heads. Learned class queries attend to the output tokens, and a class-specific dot product produces the logits. UCF101 and HMDB51 use softmax cross-entropy. Tiny-VIRAT-v2 uses sigmoid outputs and asymmetric loss because each clip may contain several action labels.

\begin{figure*}[!tbp]
\centering
\includegraphics[width=0.85\textwidth]{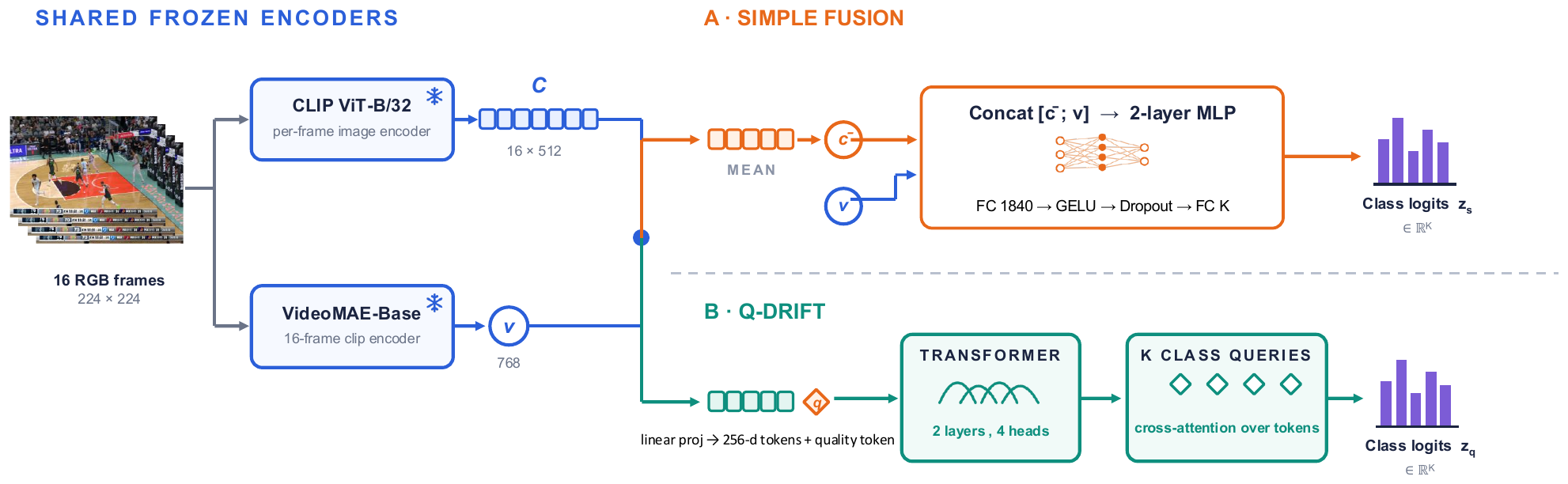}
\caption{Controlled fusion architectures. Frozen CLIP and VideoMAE produce the same features for both heads. Simple fusion uses temporal pooling and an MLP. Q-DRIFT uses projected tokens, a feature-derived quality token, a transformer, and class-query attention.}
\label{fig:architecture}
\end{figure*}

Figure~\ref{fig:architecture} summarizes the shared encoders and the two trainable heads.

\subsection{Mixed-quality consistency training}
During each epoch, the training procedure pairs the raw view of a video with a second view drawn uniformly from all nine conditions, raw included. For supervised loss $\mathcal{L}_{sup}$ and raw and degraded logits $z^r$ and $z^d$, the objective is
{\small
\begin{equation}
\mathcal{L}=\tfrac{1}{2}\bigl[\mathcal{L}_{sup}(z^r,y)+\mathcal{L}_{sup}(z^d,y)\bigr]
+\tfrac{\lambda}{K}\|p(z^d)-\operatorname{sg}[p(z^r)]\|_2^2,
\end{equation}
}
where $\lambda=0.5$, $K$ is the number of classes, $p$ denotes softmax for single-label data and sigmoid for multi-label data, and $\operatorname{sg}$ stops gradients through the raw-view prediction. A single trained head is evaluated under all nine conditions. The no-consistency ablation sets $\lambda=0$. The no-quality ablation replaces the feature-derived quality token with a constant token that retains only its learned modality embedding.

\section{Experimental Protocol}
\subsection{Datasets and metrics}
UCF101 contains 13,320 videos from 101 action classes~\cite{soomro2012ucf101}. HMDB51 contains 6,849 videos from 51 classes~\cite{kuehne2011hmdb}. Both use official split 1, top-1 accuracy, and the nine generated quality conditions. The split is held fixed across all heads, so absolute accuracies are not directly comparable with three-split results in the literature. Tiny-VIRAT-v2 contains naturally low-resolution, multi-label surveillance clips with 26 possible action labels~\cite{tirupattur2021tinyaction}: 16,950 training and 3,308 official-validation clips, evaluated with macro-F1 at a fixed 0.5 threshold (micro-F1 where noted). It tests whether results on generated degradations extend to video that is low-resolution by capture rather than by construction. All reported values are three-seed means (seeds 7, 42, 123).

Four parent recording identifiers occur in both the Tiny-VIRAT-v2 training and official validation sets, covering 1,304 training and 152 validation clips (no exact clip is duplicated). We report the official validation set for comparability with published work, and separately report a 3,156-clip source-disjoint subset that removes these shared recordings. The latter is a sensitivity check, not an official split.

\subsection{Backbone architectures}
Four frozen backbones supply features. ResNet-50 uses ImageNet supervision~\cite{he2016resnet}. CLIP ViT-B/32 uses image--text pretraining~\cite{radford2021clip}. TSM-ResNet50 adds temporal shifts to ResNet-50~\cite{lin2019tsm}. VideoMAE-Base processes the 16-frame clip jointly~\cite{tong2022videomae}. The VideoMAE loader maps the pretrained query and value bias tensors to the current implementation and initializes the key bias to zero. Results from an incompatible bare wrapper are excluded. Each raw-trained backbone is paired with a lightweight residual classification adapter.

\subsection{Training protocols}
\begin{itemize}
\item \textbf{Raw-trained baselines}: Adam, learning rate $10^{-3}$. 15 epochs for UCF101/HMDB51, 20 epochs with batch size 128 and class-balanced binary cross-entropy for Tiny-VIRAT-v2.
\item \textbf{Controlled comparison}: AdamW, 20 epochs, batch size 128, initial learning rate $3\times10^{-4}$, weight decay $10^{-4}$, cosine decay, gradient clipping. Seven heads share this optimizer, the same training videos, and the same quality sampler: VideoMAE-small, parameter-matched VideoMAE, CLIP-small, parameter-matched simple fusion, Q-DRIFT without the quality token, Q-DRIFT without consistency, and full Q-DRIFT. All use $\lambda=0.5$ except the no-consistency ablation.
\item \textbf{Few-shot}: the controlled-comparison optimizer, with $k\in\{1,5,10\}$ training videos sampled per class per seed, identical across methods. Tiny-VIRAT-v2 is excluded because a multi-label clip can belong to several class-specific support sets.
\end{itemize}
All protocols use seeds 7, 42, and 123.

\section{Results}
\subsection{Backbone sensitivity across datasets}
Table~\ref{tab:backbones} compares the four backbones after raw-only training. VideoMAE has the highest Raw, Blur8, and H264-45 score on all three datasets. CLIP has the highest Pixel32 score, although its Raw score is lower. TSM ranks second on Raw UCF101 and HMDB51, but its UCF101 accuracy decreases from 90.35\% on Raw to 3.08\% on Pixel32 and 2.59\% on Blur8. These results show that clean accuracy does not predict performance under severe degradation and that no raw-trained backbone is best for every condition.

\begin{table}[t]
\centering
\caption{Raw-trained backbone robustness (\%, three-seed mean). UCF101/HMDB51 report split-1 top-1 accuracy. Tiny-VIRAT-v2 reports fixed-0.5 macro-F1.}
\label{tab:backbones}
\scriptsize
\setlength{\tabcolsep}{2.3pt}
\begin{tabular}{llrrrr}
\toprule
Dataset & Backbone & Raw & Pixel32 & Blur8 & H264-45 \\
\midrule
\multirow{4}{*}{UCF101}
& ResNet-50 & 74.70 & 2.37 & 8.95 & 34.51 \\
& CLIP-B/32 & 71.78 & \textbf{13.14} & 5.90 & 46.18 \\
& TSM-R50 & 90.35 & 3.08 & 2.59 & 64.94 \\
& VideoMAE-B & \textbf{94.26} & 8.04 & \textbf{28.06} & \textbf{80.24} \\
\midrule
\multirow{4}{*}{HMDB51}
& ResNet-50 & 47.04 & 2.00 & 4.77 & 22.22 \\
& CLIP-B/32 & 50.09 & \textbf{9.11} & 5.19 & 31.13 \\
& TSM-R50 & 65.05 & 3.05 & 2.33 & 41.22 \\
& VideoMAE-B & \textbf{70.20} & 6.21 & \textbf{20.92} & \textbf{54.99} \\
\midrule
\multirow{4}{*}{Tiny-VIRAT}
& ResNet-50 & 34.86 & 1.66 & 3.31 & 23.09 \\
& CLIP-B/32 & 38.87 & \textbf{7.30} & 6.04 & 22.98 \\
& TSM-R50 & 37.25 & 0.56 & 3.46 & 29.53 \\
& VideoMAE-B & \textbf{47.28} & 4.71 & \textbf{9.74} & \textbf{35.00} \\
\bottomrule
\end{tabular}
\end{table}

Training a separate head for each degradation recovers part of the lost accuracy. At Pixel32, condition-matched TSM and VideoMAE obtain 27.77\% and 34.00\% on UCF101 and 18.10\% and 28.26\% on HMDB51. This approach, however, requires a different head for each condition. The controlled mixed-quality comparison below evaluates one head across all conditions.

\subsection{Controlled attribution on UCF101 and HMDB51}
Table~\ref{tab:controlled} presents the main controlled comparison. Mixed-quality training raises the UCF101 Pixel32 accuracy of VideoMAE-small to 44.94\%, compared with 8.04\% for the raw-trained VideoMAE adapter in Table~\ref{tab:backbones}. Increasing the VideoMAE head to approximately the same size as the fusion heads raises Pixel32 accuracy to 51.36\% on UCF101 and 32.98\% on HMDB51. Simple CLIP--VideoMAE fusion further raises these values to 64.63\% and 43.88\%. Its mean accuracy over all nine conditions is 88.48\% on UCF101 and 66.86\% on HMDB51, compared with 85.81\% and 63.41\% for parameter-matched VideoMAE.

Q-DRIFT obtains 61.12\% and 39.67\% Pixel32 accuracy, with nine-condition means of 86.78\% and 61.77\%. Simple fusion exceeds these Pixel32 results by 3.51 points on UCF101 and 4.21 points on HMDB51. It also exceeds Q-DRIFT's nine-condition means by 1.70 and 5.09 points. Removing the quality token changes Pixel32 accuracy to 62.37\% and 40.33\%. Removing consistency changes it to 61.58\% and 39.85\%. The direction of these changes is not consistent with a benefit from either component. Simple fusion is therefore the best model in this controlled comparison, while Q-DRIFT serves as a structured fusion baseline.

\begin{table}[t]
\centering
\caption{Controlled mixed-quality comparison (\%, three-seed mean, split-1 top-1 accuracy). VideoMAE-PM denotes the parameter-matched VideoMAE head.}
\label{tab:controlled}
\scriptsize
\setlength{\tabcolsep}{3.5pt}
\resizebox{0.95\columnwidth}{!}{%
\begin{tabular}{lrrrrrrrr}
\toprule
& \multicolumn{4}{c}{UCF101} & \multicolumn{4}{c}{HMDB51} \\
\cmidrule(lr){2-5}\cmidrule(lr){6-9}
Head & Raw & Pixel32 & Blur8 & H264-45 & Raw & Pixel32 & Blur8 & H264-45 \\
\midrule
VideoMAE-small & 96.54 & 44.94 & 66.32 & 88.09 & 74.23 & 27.08 & 41.46 & 64.60 \\
VideoMAE-PM & 96.20 & 51.36 & 69.12 & 89.02 & 74.14 & 32.98 & 46.58 & 64.03 \\
CLIP-small & 87.16 & 48.46 & 35.26 & 70.68 & 61.22 & 32.85 & 22.66 & 47.89 \\
Simple fusion & \textbf{96.62} & \textbf{64.63} & \textbf{72.83} & \textbf{90.48} & \textbf{77.60} & \textbf{43.88} & \textbf{48.32} & \textbf{66.45} \\
Q w/o quality & 96.59 & 62.37 & 68.71 & 89.45 & 71.59 & 40.33 & 44.12 & 62.31 \\
Q w/o consistency & 96.39 & 61.58 & 68.23 & 88.95 & 70.94 & 39.85 & 43.79 & 62.09 \\
Q-DRIFT & 96.35 & 61.12 & 68.04 & 89.09 & 71.15 & 39.67 & 44.36 & 62.29 \\
\bottomrule
\end{tabular}}
\end{table}

\begin{figure}[!b]
\centering
\includegraphics[width=\columnwidth]{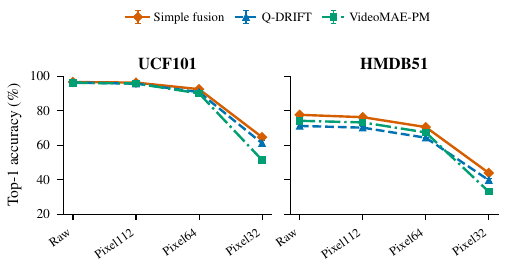}
\caption{Accuracy as spatial detail decreases. Under the same mixed-quality protocol, the heads are similar on Raw and Pixel112 video but separate at Pixel64 and Pixel32. Error bars show the standard deviation over three seeds.}
\label{fig:controlled}
\end{figure}

Figure~\ref{fig:controlled} makes the comparison visually direct. Performance is similar under mild pixelation, whereas severe detail loss exposes a clear advantage for feature fusion. Simple fusion remains above Q-DRIFT on both datasets.

\subsection{Comparison with raw and condition-matched heads}
\begin{figure}[t]
\centering
\includegraphics[width=\columnwidth]{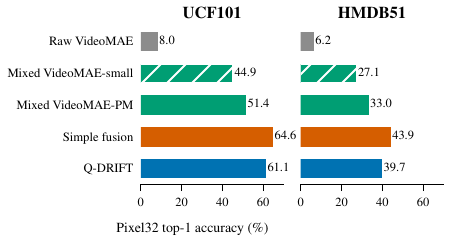}
\caption{Pixel32 performance across training protocols and classification heads. Bars show three-seed means, and architectural comparisons are controlled only among the mixed-quality heads.}
\label{fig:attribution}
\end{figure}

Table~\ref{tab:main} compares raw-trained, condition-matched, and mixed-quality heads. Mixed Q-DRIFT increases Pixel32 accuracy from 8.04\% to 61.12\% relative to raw-trained VideoMAE on UCF101 and from 6.21\% to 39.67\% on HMDB51. The controlled results in Table~\ref{tab:controlled} show that a substantial part of this difference is obtained by mixed-quality VideoMAE without fusion, and Figure~\ref{fig:attribution} places these Pixel32 values on one scale.

\begin{table}[t]
\centering
\caption{Comparison across training distributions (\%, three-seed mean). VM-R/VM-M denote raw-trained/condition-matched VideoMAE, Q-R/Q-M denote raw-trained/mixed-quality Q-DRIFT. The rows do not isolate architecture.}
\label{tab:main}
\scriptsize
\setlength{\tabcolsep}{3.5pt}
\begin{tabular}{lrrrrrrrr}
\toprule
& \multicolumn{4}{c}{UCF101} & \multicolumn{4}{c}{HMDB51} \\
\cmidrule(lr){2-5}\cmidrule(lr){6-9}
Condition & VM-R & VM-M & Q-R & Q-M & VM-R & VM-M & Q-R & Q-M \\
\midrule
Raw       & 94.26 & 94.26 & \textbf{96.45} & 96.35 & 70.20 & 70.20 & 69.89 & \textbf{71.15} \\
Pixel112  & 91.80 & 93.28 & 94.56 & \textbf{95.66} & 66.99 & 69.74 & 65.90 & \textbf{70.15} \\
Pixel64   & 74.18 & 85.13 & 79.80 & \textbf{90.77} & 54.23 & 64.20 & 45.71 & \textbf{64.31} \\
Pixel32   &  8.04 & 34.00 &  9.75 & \textbf{61.12} &  6.21 & 28.26 &  5.56 & \textbf{39.67} \\
Blur4     & 80.36 & 86.73 & 78.16 & \textbf{90.21} & 58.82 & 64.29 & 42.22 & \textbf{64.40} \\
Blur8     & 28.06 & 57.66 & 20.39 & \textbf{68.04} & 20.92 & 44.18 &  8.19 & \textbf{44.36} \\
JPEG25    & 91.76 & 92.61 & 93.77 & \textbf{94.88} & 66.71 & 69.24 & 64.53 & \textbf{70.02} \\
H264-35   & 92.58 & 93.20 & 94.39 & \textbf{94.85} & 68.82 & \textbf{69.69} & 63.16 & 69.54 \\
H264-45   & 80.24 & 86.63 & 81.25 & \textbf{89.09} & 54.99 & 61.76 & 48.52 & \textbf{62.29} \\
\bottomrule
\end{tabular}
\end{table}

Q-DRIFT exceeds condition-matched VideoMAE at UCF101 Pixel32 and Blur8, but this comparison still changes both the input representation and the training distribution, so architectural conclusions rely on Table~\ref{tab:controlled}, where every head follows the same protocol.

The largest differences between raw-only and mixed-quality training occur at Pixel32 and Blur8. Differences are smaller for Raw, Pixel112, JPEG25, and H264-35.

Video-level 95\% paired bootstrap confidence intervals for mixed Q-DRIFT minus raw-trained VideoMAE place every UCF101 condition above zero, most clearly at Pixel32 ($+53.08$, [51.70, 54.47]) and Blur8 ($+39.98$, [38.62, 41.34]). On HMDB51 the Pixel32 ($+33.46$, [31.37, 35.62]) and Blur8 ($+23.44$, [21.39, 25.51]) intervals are above zero, while the Raw and H264-35 intervals contain zero. This confirms the effect of mixed-quality training under severe degradation, but it changes the training distribution and the head together and so does not bear on the architectural comparison in Table~\ref{tab:controlled}.

\subsection{Label and computational efficiency}
Table~\ref{tab:fewshot} evaluates training with 1, 5, and 10 videos per class. VideoMAE has the highest Raw accuracy at one and five shots. Mixed-quality Q-DRIFT has the highest Pixel32 accuracy at every shot count. With ten videos per class, its Pixel32 accuracy is 38.57\% on UCF101, compared with 11.67\% for raw-trained Q-DRIFT and 7.32\% for raw-trained VideoMAE. On HMDB51, the corresponding values are 25.12\%, 10.00\%, and 5.01\%. Exposure to degraded training views therefore improves few-shot robustness. Simple fusion was not included in this experiment, so the table does not compare the two fusion heads.

\begin{table}[t]
\centering
\caption{Few-shot split-1 accuracy (\%, three-seed mean). VM-R denotes raw-trained VideoMAE. Q-R/Q-M denote raw/mixed Q-DRIFT.}
\label{tab:fewshot}
\scriptsize
\setlength{\tabcolsep}{2.2pt}
\begin{tabular}{lrrrrrr}
\toprule
Dataset & Shot & VM-R Raw & Q-M Raw & VM-R P32 & Q-R P32 & Q-M P32 \\
\midrule
\multirow{3}{*}{UCF101}
& 1  & \textbf{81.76} & 51.73 & 6.56 & 5.67 & \textbf{11.97} \\
& 5  & \textbf{91.83} & 89.10 & 7.49 & 10.17 & \textbf{30.42} \\
& 10 & 93.41 & \textbf{93.53} & 7.32 & 11.67 & \textbf{38.57} \\
\midrule
\multirow{3}{*}{HMDB51}
& 1  & \textbf{46.17} & 26.80 & 5.73 & 4.97 & \textbf{9.65} \\
& 5  & \textbf{61.63} & 53.64 & 5.56 & 7.56 & \textbf{19.15} \\
& 10 & \textbf{66.14} & 63.16 & 5.01 & 10.00 & \textbf{25.12} \\
\bottomrule
\end{tabular}
\end{table}

Simple fusion and Q-DRIFT contain 2.546M and 2.562M trainable parameters, with median FP16 head latencies of 0.048 and 0.469\,ms per 16-frame video, so simple fusion is $9.8\times$ faster at the head. Both use the same two frozen encoders (CLIP visual 87.85M, VideoMAE encoder 86.23M), so the complete pipelines are nearly identical at 176.63M and 176.64M parameters and 9.60 and 10.02\,ms of sequential model computation, excluding decoding and preprocessing. The head is therefore small, but the two-encoder system is not.

\subsection{Tiny-VIRAT-v2}
Table~\ref{tab:tinybase} reports raw-trained backbone results on the official validation set. VideoMAE obtains the highest macro-F1 at 47.3\%. TSM has higher macro-recall than ResNet-50 but lower macro-F1 than CLIP and VideoMAE. Temporal modeling alone does not address its low resolution and class imbalance.

\begin{table}[t]
\centering
\caption{Tiny-VIRAT-v2 official-validation performance (\%, mean $\pm$ standard deviation). Fixed threshold 0.5.}
\label{tab:tinybase}
\setlength{\tabcolsep}{3.8pt}
\begin{tabular}{lrrr}
\toprule
Model & Macro-P & Macro-R & Macro-F1 \\
\midrule
ResNet-50 & 33.5$\pm$1.5 & 41.1$\pm$1.0 & 34.9$\pm$1.2 \\
CLIP-B/32 & 32.8$\pm$0.9 & 58.2$\pm$0.6 & 38.9$\pm$1.0 \\
TSM-R50   & 32.2$\pm$1.2 & 59.8$\pm$1.5 & 37.2$\pm$1.3 \\
VideoMAE-B& 43.8$\pm$0.5 & 62.6$\pm$1.5 & \textbf{47.3$\pm$1.0} \\
\bottomrule
\end{tabular}
\end{table}

Table~\ref{tab:tinycontrolled} applies the controlled mixed-quality protocol to Tiny-VIRAT-v2. VideoMAE-small and simple fusion obtain similar Raw macro-F1, at 49.31\% and 49.12\%. Over all nine conditions, simple fusion obtains 44.74\% and parameter-matched VideoMAE obtains 44.47\%. This 0.27-point difference is smaller than the variation across seeds and is treated as a tie. The best model also changes by condition: simple fusion leads on Blur8, parameter-matched VideoMAE leads on H264-45, and Q-DRIFT without the quality token leads on Pixel32. Full Q-DRIFT does not lead under any of the four reported conditions. Unlike UCF101 and HMDB51, Tiny-VIRAT-v2 does not show a consistent advantage for feature fusion over parameter-matched VideoMAE.

\begin{table}[t]
\centering
\caption{Controlled Tiny-VIRAT-v2 macro-F1 (\%, three-seed mean) on official validation with fixed threshold 0.5. ``Avg.'' averages all nine conditions.}
\label{tab:tinycontrolled}
\scriptsize
\setlength{\tabcolsep}{2.6pt}
\begin{tabular}{lrrrrr}
\toprule
Head & Raw & Pixel32 & Blur8 & H264-45 & Avg. \\
\midrule
VideoMAE-small & \textbf{49.31} & 27.09 & 36.90 & 46.38 & 43.69 \\
VideoMAE-PM & 49.02 & 29.31 & 40.19 & \textbf{48.12} & 44.47 \\
CLIP-small & 39.54 & 28.27 & 23.52 & 35.19 & 34.20 \\
Simple fusion & 49.12 & 33.01 & \textbf{41.41} & 47.22 & \textbf{44.74} \\
Q w/o quality & 45.35 & \textbf{37.42} & 39.75 & 43.48 & 42.71 \\
Q w/o consistency & 46.21 & 36.22 & 39.35 & 42.65 & 42.14 \\
Q-DRIFT & 44.46 & 36.46 & 40.39 & 43.07 & 42.16 \\
\bottomrule
\end{tabular}
\end{table}

Table~\ref{tab:tinysens} compares raw-only and mixed-quality Q-DRIFT on the official and source-disjoint validation sets. On the official set, mixed training reduces Raw macro-F1 from 46.10\% to 44.46\% but increases Pixel32 macro-F1 from 9.36\% to 36.46\%. Removing validation clips with parent recordings present in training reduces mixed-model Raw macro-F1 to 38.98\%, while Pixel32 remains at 32.54\%. The result indicates sensitivity to recording-source overlap and shows that robustness to generated degradation does not ensure the same performance on naturally low-resolution video.

\begin{table}[t]
\centering
\caption{Q-DRIFT macro-F1 (\%, three-seed mean) on Tiny-VIRAT-v2. ``Disjoint'' removes validation clips whose parent recording identifier occurs in training.}
\label{tab:tinysens}
\setlength{\tabcolsep}{3.5pt}
\begin{tabular}{llrrr}
\toprule
Train & Evaluation & Raw & Pixel32 & Blur8 \\
\midrule
Raw & Official & 46.10 & 9.36 & 9.20 \\
Raw & Disjoint & 38.56 & 9.66 & 8.11 \\
Mixed & Official & 44.46 & 36.46 & 40.39 \\
Mixed & Disjoint & 38.98 & 32.54 & 36.24 \\
\bottomrule
\end{tabular}
\end{table}

The Pixel32 and Blur8 gains from mixed training therefore remain on the source-disjoint subset, while Raw macro-F1 decreases for both training methods after shared recording sources are removed.

\section{Discussion and Limitations}
The results support three main conclusions. First, the best clean-video representation is not necessarily the best after severe pixelation. Second, mixed-quality supervision explains a large part of the difference between raw-trained VideoMAE and mixed Q-DRIFT. Third, CLIP and VideoMAE features provide complementary information on UCF101 and HMDB51, but a two-layer MLP uses this information more effectively than the tested quality-conditioned transformer.

Tiny-VIRAT-v2 marks the boundary of the fusion result. Simple fusion is $+0.27$ points from parameter-matched VideoMAE over the nine conditions and Q-DRIFT is $-2.30$ points, so neither head has a usable average advantage on naturally low-resolution video, and different heads lead under different degradations. The gap between micro-F1 and macro-F1 indicates lower performance on less frequent classes, some of which have few validation positives. Per-class thresholds selected on the validation set are excluded because they would use evaluation labels to tune the reported result.

Three limitations bound these conclusions. Frozen features isolate the effect of the head but do not measure end-to-end adaptation. Training and test share degradation families, leaving unseen corruptions untested. Three seeds are insufficient to interpret small differences as improvements. Further, the source-disjoint Tiny-VIRAT-v2 subset does not replace a source-held-out training protocol, the few-shot experiment omits simple fusion, and latency excludes decoding and is GPU-specific.

\section{Conclusion}
This study evaluated frozen action-recognition features under spatial downsampling, blur, and compression. Mixed-quality training substantially improved performance under severe degradation. On UCF101 and HMDB51, combining CLIP and VideoMAE features improved accuracy beyond parameter-matched VideoMAE, but a two-layer MLP performed better than Q-DRIFT. The quality token and consistency loss did not provide a consistent improvement. On Tiny-VIRAT-v2, simple fusion and parameter-matched VideoMAE achieved similar average macro-F1, and the best head depended on the degradation. These findings support mixed-quality training and complementary features, but not the added complexity of the tested quality-conditioned transformer. Future work should evaluate all three UCF101 and HMDB51 splits, test unseen degradations, define a source-held-out Tiny-VIRAT-v2 protocol, and study a compact model that does not require both encoders.

\balance
{\footnotesize
\bibliographystyle{IEEEtran}
\bibliography{references}
}
\end{document}